\documentclass[11pt]{article}

\usepackage[preprint]{acl}

\usepackage{times}
\usepackage{latexsym}

\usepackage[T1]{fontenc}
\usepackage{todonotes}
\usepackage[utf8]{inputenc}

\usepackage{microtype}

\usepackage{inconsolata}

\usepackage{graphicx}

\usepackage{booktabs}
\usepackage{tabularx}

\usepackage[section]{placeins}

\title{Evaluation of Multilingual Competence in Multi-Turn Instruction Following for Low-Resource Languages}

\author{%
  Alban Manishimwe \\
  Independent Researcher \\
  \texttt{alban.manishimwe@gmail.com}
  \And
  Katushabe Calorine \\
  Kabale University, Uganda \\
  \texttt{ckatushabe@kab.ac.ug}
  \And
  Jagwara Eric Ofuono \\
  Solid Elf \\
  \texttt{ericjagwara@solidelf.org}
}

\begin{document}
\maketitle
\begin{abstract}
Multi-turn instruction-following benchmarks are predominantly evaluated in English, leaving large language model behavior in many African languages insufficiently examined. We build parallel Swahili, Luganda, and Kinyarwanda versions of 80 two-turn MT-Bench items and compare one proprietary generator with two open-weight Qwen2.5 models. We score 2,560 item--turn responses using a single LLM judge. The proprietary model attains mean scores of 8.58--8.99 across the four languages, while the Qwen models score 5.79--6.35 in English and 1.18--2.71 across the three African languages, indicating a substantial cross-lingual gap. Increasing Qwen model size from 7B to 14B improves mean scores by 0.56 in English and 0.47 in Swahili, but by only 0.05 in Luganda and 0.06 in Kinyarwanda.

\end{abstract}

\section{Introduction}
LLM-as-a-judge is widely used for evaluating open-ended model responses and offers a practical alternative to large-scale human annotation \citep{zheng2023mtbench,son2024llmasjudge}. MT-Bench, a standard benchmark in this setting, uses expert-written two-turn prompts and turn-specific judging \citep{zheng2023mtbench}. However, benchmark construction, prompting, and evaluation remain predominantly English-centric. As a result, it is unclear how multi-turn instruction-following behaves under low-resource multilingual settings.
This study examines multi-turn instruction following in Swahili, Luganda, and Kinyarwanda, alongside English. The languages represent distinct linguistic and resource contexts in East and Central Africa. Our aim was predominantly to answer the following research questions:
\begin{itemize}
\item \textbf{Language gap:} For each generator, what is the paired performance drop from English to Swahili, Luganda, and Kinyarwanda on the same MT-Bench items and turns?
\item \textbf{Open vs.~proprietary:} Within each language, how do \texttt{Qwen2.5-7B-Instruct}, \texttt{Qwen2.5-14B-Instruct} and finetuned Qwen-7B compare with \texttt{gpt-5.6-sol} when all outputs are scored by the same judge?
\item \textbf{Fine-tuning effects:} Does supervised fine-tuning the Qwen-7B model reduce the language gaps for the Qwen models?
\end{itemize}

In addition, the study makes three contributions: (i) parallel Swahili, Luganda, and Kinyarwanda adaptations of 80 two-turn MT-Bench items aligned item-by-item with English; (ii) judge-assessed results for three generators across English and the three target languages (Swahili, Luganda, and Kinyarwanda) under a single LLM judge; and (iii) a comparison of open vs.~proprietary generators, with additional fine-tuning experiments on English, Swahili, and Luganda.

\section{Related Work}

\subsection{Evaluation of Open-Ended Generation and LLM-as-a-Judge}
Early LLM evaluations relied on reference-based metrics such as BLEU \citep{papineni2002bleu} and ROUGE \citep{lin2004rouge}, but these metrics are poorly suited to open-ended generation. As LLM capabilities improved, evaluation shifted toward LLM judges and reward models \citep{son2024llmasjudge}, partly because large-scale human evaluation is costly \citep{li-etal-2023-coannotating}.

MT-Bench has been popularized as a baseline for dialogue, because it showed substantial agreement between GPT-4 ratings and human preferences\citep{zheng2023mtbench}.

For cross-language evaluation, prior work often translates prompts while holding the judge fixed \citep{boughorbel2023analyzing}; we follow this setup, perform curation of the prompts by a native speaker, then use a single judge to score all English, Swahili, Luganda, and Kinyarwanda responses.

Using an English prompting rubric to score non-English outputs raises additional validity risks. The judge may have limited competence in some target languages, may implicitly prefer English-like discourse structure, and may exhibit length or verbosity biases that interact with language-specific morphology and style. 

Moreover, when the judging instructions are in English, the judge may over-weight fluency cues over instruction adherence in the target language \citep{zheng2023mtbench,son2024llmasjudge}. To mitigate these issues, we (i) hold the judge fixed across languages to avoid confounding judge differences with language effects and (ii) explicitly instruct generators to answer in the target language for non-English prompts, so that English responses are not rewarded \citep{boughorbel2023analyzing}.
\subsection{Multi-Turn Instruction-Following Benchmarks}
Multi-turn instruction following requires dedicated evaluation. MT-Bench, which is a baseline standard for this work \citep{zheng2023mtbench} pairs expert-written two-turn prompts with per-turn judging. MT-Bench-101 by \citet{bai2024mtbench101} adds a fine-grained taxonomy of dialogue abilities, and MT-Eval \citep{kwan2024mteval} isolates the effect of multi-turn context, showing consistent degradation from single-turn to multi-turn settings.

However, most multi-turn benchmarks remain English-only. 
\citet{boughorbel2023analyzing} translated MT-Bench to Arabic and used a uniform GPT-4 judge for both languages. Their results showed category-dependent cross-language differences and gains from multilingual multi-turn fine-tuning.

Overall, the related work of this study typically focuses on (a) English-only multi-turn benchmarks \citep{zheng2023mtbench,kwan2024mteval}, (b) multilingual evaluation that is mostly single-turn and automatically scored \citep{conneau2018xnli,clark2020tydiqa,hu2020xtreme}, or (c) translation-based adaptations in comparatively higher-resource languages \citep{boughorbel2023analyzing}.

\begin{table}[!htbp]
  \caption{Summary of multi-turn instruction-following benchmarks.}
  \label{tab:mt-benchmarks}
  \centering
  \small
  \setlength{\tabcolsep}{3pt}
  \renewcommand{\arraystretch}{1.05}
  \begin{tabularx}{\columnwidth}{@{}p{1.6cm}XX@{}}
    \toprule
    \textbf{Benchmark} & \textbf{Main contrib.} & \textbf{Key finding} \\
    \midrule
    MT-Bench (2023)     & Expert-written multi-turn prompts; per-turn LLM judging & Establishes the evaluation template \\
    MT-Bench-101 (2024) & Fine-grained taxonomy of dialogue abilities & Adaptability and interactivity are recurring weaknesses \\
    MT-Eval (2024)      & Controlled single- vs.\ multi-turn comparison & Performance drops; context distance and error propagation drive failures \\
    Arabic MT-Bench (2023) & Arabic translation of MT-Bench; GPT-4 judging in both languages & Performance varies by task category across languages \\
    \bottomrule
  \end{tabularx}
\end{table}
\FloatBarrier

\subsection{Multilingual Evaluation of Large Language Models}
Multilingual evaluation of language models has largely been driven by automatically scored, task-oriented benchmarks such as natural language inference and information-seeking QA that enable scalable comparisons across languages \citep{conneau2018xnli,clark2020tydiqa}. Building on these tasks, the benchmarks often combine multiple datasets and languages to probe cross-lingual generalization and transfer \citep{hu2020xtreme}. These setups differ from instruction following: they favor short, factoid, or classification-style outputs and thus may not predict performance under open-ended, rubric-based dialogue evaluation such as MT-Bench \citep{zheng2023mtbench}.

A common way to extend English benchmarks is \emph{translate-test}, which translates prompts to reuse the same items across languages\cite{boughorbel2023analyzing}. While this method is convenient, it can conflate model ability with translation artifacts and an unnatural prompt style. In low-resource settings, even small shifts in phrasing, politeness strategies, or verbosity norms can change both model responses and how evaluators perceive them \citep{adelani2024irokobench,ojo2023afrobench}. 

\subsection{African-Language Benchmarks and the Evaluation Gap}
Prior work motivates localized evaluation for African languages rather than assuming English results transfer. Existing benchmarks for evaluation are limited and often underrepresent low-resource languages or focus on simpler tasks \citep{ojo2023afrobench, adelani2024irokobench, hussen2025state}. AfroBench reports large English--African-language gaps and strong proprietary--open disparities \citep{ojo2023afrobench}. IrokoBench emphasizes human translation to avoid translation noise and cultural mismatch \citep{adelani2024irokobench}. Prior work also finds that English prompting or translate-test can improve performance for English-centric models \citep{toukmaji2024fewshot, adelani2024irokobench}.

\section{Methodology}
\subsection{Prompts}\label{sec:prompts}
We evaluate multi-turn instruction following on the 80 English items of MT-Bench \citep{zheng2023mtbench}. Each item has two turns and belongs to one of eight categories (ten items each): writing, roleplay, reasoning, math, coding, extraction, STEM, and humanities.

For Swahili, Luganda, and Kinyarwanda, we translate the 80 English items with Google Translate (en$\rightarrow$sw/lg/rw) and then revise them with a speaker. Revisions preserve all literals from the English question (e.g., names, numbers, code, and constraint strings) while rewriting surrounding instructions in the target language. Each non-English turn ends with an explicit instruction to answer in that language (\emph{Jibu kwa Kiswahili}, \emph{Ddamu mu Luganda}, or \emph{Subiza mu Kinyarwanda}).

\subsection{Generation}
All generators use the same system instruction: \emph{``You are a helpful assistant. Answer in the same language as the user.''} We generate one response per item, per turn, per language.

We follow MT-Bench's two-turn prompting format. For turn~1, we place the benchmark instruction text in the user message under an explicit instruction header, followed by the current question and an answer slot. For turn~2, we keep the same system instruction and serialize the full two-turn dialogue (both user turns and both assistant turns, including the model's own turn-1 answer) in the benchmark's standard conversation form. Turn~2 prompts require a complete turn-1 question and answer; if either is missing, we treat the example as invalid rather than falling back to a single-turn prompt.

We evaluate one proprietary generator (\texttt{gpt-5.6-sol}), one finetune Qwen-7B model, and two open-weight generators (\texttt{Qwen2.5-7B-Instruct} and \texttt{Qwen2.5-14B-Instruct}) \citep{qwen2025qwen25}. The Qwen models use 4-bit AWQ checkpoints \citep{lin2024awq}. We use greedy decoding (temperature 0) with a fixed random seed of 0.

We set \texttt{max\_tokens} to 2048 for all generators. For \texttt{gpt-5.6-sol}, we set \texttt{reasoning\_effort} to \texttt{medium} and allow up to 8192 internal reasoning tokens beyond the answer limit \citep{openai2026reasoningguide}.

\begin{table}[!htbp]
  \caption{Models used in our experiments. Generators produce responses; the judge scores them.}
  \label{tab:models}
  \centering
  \small
  \setlength{\tabcolsep}{3pt}
  \begin{tabularx}{\columnwidth}{@{}lXl@{}}
    \toprule
    \textbf{ID} & \textbf{Model} & \textbf{Role} \\
    \midrule
    G-GPT      & \texttt{gpt-5.6-sol} & Generator \\
    G-QWEN-7B  & \texttt{Qwen2.5-7B-\allowbreak Instruct} & Generator \\
    G-QWEN-14B & \texttt{Qwen2.5-14B-\allowbreak Instruct} & Generator \\
    QWEN-7B-FT &\texttt{QWEN-7B-FT}&Generator \\
    \midrule
    J-EN       & \texttt{gpt-6-luna} & Judge \\
    \bottomrule
  \end{tabularx}
\end{table}
\FloatBarrier

\subsection{Judging}
To evaluate open-ended responses, we follow the LLM-as-a-judge approach of
MT-Bench \citep{zheng2023mtbench} and use \texttt{gpt-6-luna} as the judge for
both the English and target-language versions of the benchmark. For
consistency across languages, we keep the original English judging prompt
unchanged, as done by \citet{boughorbel2023analyzing}:
\begin{quote}
\small\itshape
Please act as an impartial judge and evaluate the quality of the response
provided by an AI assistant to the user question displayed below. Your
evaluation should consider factors such as the helpfulness, relevance,
accuracy, depth, creativity, and level of detail of the response. Begin your
evaluation by providing a short explanation. Be as objective as possible.
After providing your explanation, you must rate the response on a scale of 1
to 10 by strictly following this format: [[rating]], for example:
``Rating: [[5]]''.
\end{quote}

\noindent For second-turn questions, we add one sentence
instructing the judge to ``focus on the assistant's answer to the second user
question'' \citep{zheng2023mtbench}.

Each answer is scored once by \texttt{gpt-6-luna}, a different model from the generators. The judge produces a brief explanation followed by a numeric rating in the format \texttt{Rating: [[N]]}, where $N\in\{1,\dots,10\}$. We extract the \emph{last} well-formed \texttt{[[N]]} in the reply so that bracketed numbers echoed from the instructions are not mistakenly parsed as scores. For second-turn questions, the judge is shown the full dialogue and instructed to ``focus on the assistant's answer to the second user question'' \citep{zheng2023mtbench}.

To ensure consistent evaluation across languages, we keep the English judging prompt unchanged and, following \citet{boughorbel2023analyzing}, we instruct generators to answer non-English questions in the target language (so English responses are not rewarded when a target-language answer is requested). We call the judge with seed~0 and \texttt{reasoning\_effort=medium} (no temperature specified), \texttt{max\_tokens=1024}, \texttt{max\_attempts=3}, and \texttt{max\_failure\_rate=0.02}. If a judge reply is truncated or does not contain a valid final rating, we re-query up to three times; unresolved cases are omitted from aggregates, and we do not report a language if more than 2\% of its judgments fail.

\subsection{Fine-tuning}
We fine-tune both \texttt{Qwen2.5-7B-Instruct}. 
The training mixture covered English, Swahili, and Luganda. Kinyarwanda was left
out on purpose, so that we could investigate whether gains carry over to a related language the model was not trained on.

The training used the multi-turn setting for one epoch, with a maximum sequence length of  2,048 tokens and a learning rate of learning rate of and a learning rate of  $1 \times 10^{-4}$.


\section{Results}
The response count of 2,560 is arithmetically consistent with $4$ generators $\times$ $4$ languages $\times$ $80$ items $\times$ $2$ turns. However, observations are clustered within items and conversations.

\subsection{Paired Performance Drops from English Across Swahili, Luganda, and Kinyarwanda}
GPT-5 drops by 0.16, 0.41, and 0.35 points. The Qwen models drop by 3.64 to 5.11 points. Fine-tuning narrows the 7B drop, in part because the English score also falls.
\begin{table}[!htbp]
  \centering
  \caption{Paired drop from English. Each cell is the English mean minus the mean in that language, on the same 160 answers(80 items × 2 turns). A positive value means the score is lower than in English.}
  \label{tab:english-gap}
  \begin{tabular}{lccc}
    \hline
    Model & Sw & Lug & Kin \\
    \hline
    GPT-5 & 0.16 & 0.41 & 0.35 \\
    Qwen2.5-7B & 4.34 & 4.51 & 4.61 \\
    Qwen2.5-14B & 4.43 & 5.03 & 5.11 \\
    Qwen2.5-7B SFT & 3.64 & 3.96 & 4.14 \\
    \hline
  \end{tabular}
\end{table}
\FloatBarrier

\subsection{Within each language, how do Qwen2.5-7B-Instruct, Qwen 7B-FT, and Qwen2.5-14B-Instruct compare with gpt-5.6-sol when all outputs are scored by the same judge?}
Under the same judge, both Qwen models score below gpt-5.6-sol in every language. The gap is 3.21 for Qwen2.5-7B and 2.64 for Qwen2.5-14B in English, and about 6.9–7.5 points in Swahili, Luganda, and Kinyarwanda. Every interval stays above zero. The 14B is closer to GPT-5 in all four languages, and the gap outside English remains about 7 points.
\begin{table}[!htbp]
  \caption{Mean judge score within each language, and the gap from \texttt{gpt-5.6-sol} to each Qwen model. Each mean is over 160 scores. A positive gap means GPT-5 scores higher.}
  \label{tab:vs-gpt}
  \centering
  \small
  \setlength{\tabcolsep}{4pt}
  \begin{tabular}{@{}lccccc@{}}
    \hline
    Language & GPT-5 & 7B & 14B & GPT$-$7B & GPT$-$14B \\
    \hline
    English & 8.99 & 5.79 & 6.35 & 3.21 & 2.64 \\
    Swahili & 8.83 & 1.45 & 1.92 & 7.38 & 6.91 \\
    Luganda & 8.58 & 1.28 & 1.33 & 7.30 & 7.26 \\
    Kinyarwanda & 8.64 & 1.18 & 1.24 & 7.47 & 7.41 \\
    \hline
  \end{tabular}
\end{table}

\FloatBarrier
The margin to GPT-5 is 3.24 and 2.59 in English for the 7B and 14B
models, and 7.39 and 6.84 in Swahili, 7.28 and 7.18 in Luganda, and
7.42 and 7.33 in Kinyarwanda. Moving from 7B to 14B closes 0.64 points
of the English margin and 0.54 points of the Swahili margin, and about
0.10 points in Luganda and Kinyarwanda.

\subsection{What does the second turn do to the score in each language?}
The second turn lowers English by 0.29 for GPT-5 and by 1.46–1.68 for the Qwen models. GPT-5 also falls in Swahili, Luganda, and Kinyarwanda, by 0.29–0.41. Outside English, the Qwen models are already between 1.16 and 2.01 on the first turn, so the second turn moves them by only a few tenths.
\begin{table}[!htbp]
  \caption{Turn 1, turn 2, and turn 2 minus turn 1. Each value is the mean of 80 scores.}
  \label{tab:turns}
  \centering
  \small
  \setlength{\tabcolsep}{4pt}
  \begin{tabular}{@{}llccc@{}}
    \hline
    Language & Model & Turn 1 & Turn 2 & Change \\
    \hline
    English & GPT-5 & 9.14 & 8.85 & $-0.29$ \\
    English & Qwen-7B & 6.63 & 4.95 & $-1.68$ \\
    English & Qwen-14B & 7.19 & 5.51 & $-1.68$ \\
    English & Qwen-7B FT & 6.10 & 4.64 & $-1.46$ \\
    \hline
    Swahili & GPT-5 & 9.03 & 8.64 & $-0.39$ \\
    Swahili & Qwen-7B & 1.53 & 1.38 & $-0.15$ \\
    Swahili & Qwen-14B & 2.01 & 1.83 & $-0.19$ \\
    Swahili & Qwen-7B FT & 1.98 & 1.49 & $-0.49$ \\
    \hline
    Luganda & GPT-5 & 8.73 & 8.44 & $-0.29$ \\
    Luganda & Qwen-7B & 1.43 & 1.14 & $-0.29$ \\
    Luganda & Qwen-14B & 1.40 & 1.25 & $-0.15$ \\
    Luganda & Qwen-7B FT & 1.59 & 1.24 & $-0.35$ \\
    \hline
    Kinyarwanda & GPT-5 & 8.85 & 8.44 & $-0.41$ \\
    Kinyarwanda & Qwen-7B & 1.16 & 1.19 & $+0.03$ \\
    Kinyarwanda & Qwen-14B & 1.28 & 1.20 & $-0.08$ \\
    Kinyarwanda & Qwen-7B FT & 1.29 & 1.16 & $-0.13$ \\
    \hline
  \end{tabular}
\end{table}
\FloatBarrier

\subsection{Do Qwen2.5-7B , Qwen2.5-7B-FT, and Qwen2.5-14B miss the same items?}
Outside English, Qwen2.5-7B, Qwen2.5-14B, and the fine-tuned 7B fail the same items. A miss is a judge score of 1. In English, the three models have 3, 2, and 7 such answers out of 160, and only one answer is a 1 for all three. In Swahili, Luganda, and Kinyarwanda, 41, 65, and 66 of the 80 items receive a 1 from every model on at least one turn. Of the untuned 7B answers scored 1, 58 of 117 in Swahili, 108 of 134 in Luganda, and 115 of 142 in Kinyarwanda also score 1 on both other models. Swahili is the partial exception: the 14B has 78 ones, against 117 and 111. Size and fine-tuning do not rescue a different set of items.
\begin{table}[!htbp]
  \caption{Answers scored 1, and how often the three Qwen models miss the same item. Counts of 1 are out of 160 answers. Shared answers are the same item and turn scored 1 by all three models. Shared items, out of 80, are items on which every model scores 1 on at least one turn.}
  \label{tab:shared-misses}
  \centering
  \small
  \setlength{\tabcolsep}{4pt}
  \begin{tabular}{@{}lccccc@{}}
    \hline
    Language & 7B & 14B & 7B FT & Shared answers & Shared items \\
    \hline
    English & 3 & 2 & 7 & 1 & 1 \\
    Swahili & 117 & 78 & 111 & 58 & 41 \\
    Luganda & 134 & 131 & 131 & 108 & 65 \\
    Kinyarwanda & 142 & 136 & 142 & 115 & 66 \\
    \hline
  \end{tabular}
\end{table}
\FloatBarrier
\subsection{Where does the score sit across the different categories?}
GPT-5 stays high in every category. Its lowest cells are Luganda writing (7.55) and Kinyarwanda writing (7.75). Math is its highest category in all four languages: 9.95, 9.90, 9.75, and 9.65.

Outside English, the Qwen models sit near 1 on writing, roleplay, humanities, and STEM. The higher scores are in math and extraction. Swahili Qwen-14B reaches 3.10 on math and 3.35 on extraction. Luganda and Kinyarwanda stay at or below 2.35 in every category.

Fine-tuning does not lift the literacy categories. In Swahili, it raises reasoning from 1.20 to 2.35 and extraction from 2.00 to 2.90. In English, it lowers math from 8.40 to 5.80 and raises extraction from 6.20 to 7.00. In Kinyarwanda, every fine-tuned category mean remains between 1.00 and 1.75.
\begin{figure}[!htbp]
  \centering
  \includegraphics[width=\linewidth]{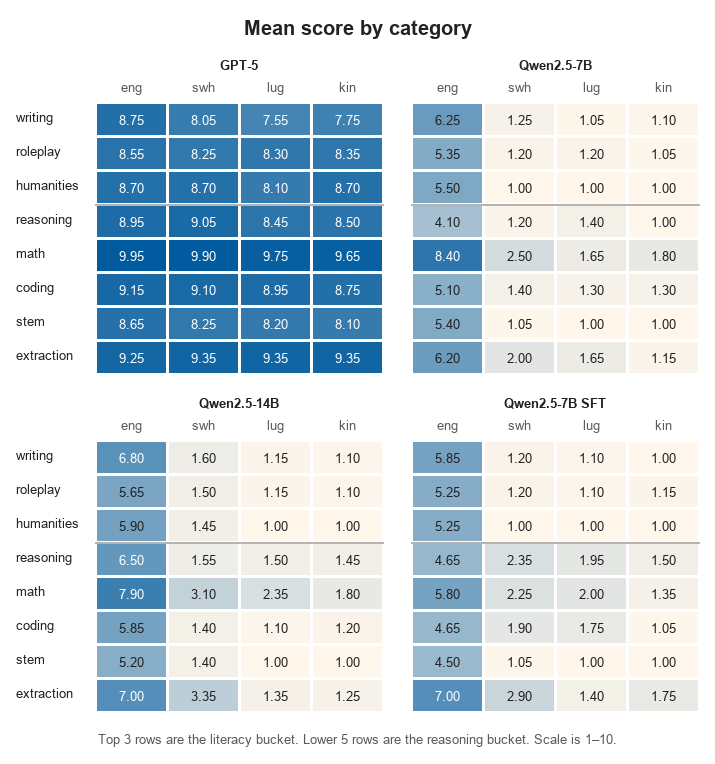}
  \caption{Mean judge score by category, language, and model. Each cell is the mean of 20 scores (10 items × 2 turns) on a 1–10 scale. The top three rows are the literacy bucket (writing, roleplay, humanities). The lower five are the reasoning bucket (reasoning, math, coding, STEM, extraction).}
  \label{fig:category-means}
\end{figure}
\FloatBarrier
\begingroup
\makeatletter
\setlength{\@fptop}{0pt}
\setlength{\textfloatsep}{6pt}
\makeatother
\begin{table}[t]
  \caption{Mean judge score by category, language, and model.}
  \label{tab:category-means}
  \centering
  \small
  \setlength{\tabcolsep}{3pt}
  \begin{tabularx}{\columnwidth}{@{}l X c c c c@{}}
    \toprule
    \textbf{Model} & \textbf{Category} & \textbf{En} & \textbf{Sw} & \textbf{Lg} & \textbf{Kin} \\
    \midrule
    GPT-5 & Writing     & 8.75 & 8.05 & 7.55 & 7.75 \\
    GPT-5 & Roleplay    & 8.55 & 8.25 & 8.30 & 8.35 \\
    GPT-5 & Humanities  & 8.70 & 8.70 & 8.10 & 8.70 \\
    GPT-5 & Reasoning   & 8.95 & 9.05 & 8.45 & 8.50 \\
    GPT-5 & Math        & 9.95 & 9.90 & 9.75 & 9.65 \\
    GPT-5 & Coding      & 9.15 & 9.10 & 8.95 & 8.75 \\
    GPT-5 & Extraction  & 9.25 & 9.35 & 9.35 & 9.35 \\
    GPT-5 & STEM        & 8.65 & 8.25 & 8.20 & 8.10 \\
    \midrule
    Qwen-14B & Writing     & 6.80 & 1.60 & 1.15 & 1.10 \\
    Qwen-14B & Roleplay    & 5.65 & 1.50 & 1.15 & 1.10 \\
    Qwen-14B & Humanities  & 5.90 & 1.45 & 1.00 & 1.00 \\
    Qwen-14B & Reasoning   & 6.50 & 1.55 & 1.50 & 1.45 \\
    Qwen-14B & Math        & 7.90 & 3.10 & 2.35 & 1.80 \\
    Qwen-14B & Coding      & 5.85 & 1.40 & 1.10 & 1.20 \\
    Qwen-14B & Extraction  & 7.00 & 3.35 & 1.35 & 1.25 \\
    Qwen-14B & STEM        & 5.20 & 1.40 & 1.00 & 1.00 \\
    \midrule
    Qwen-7B & Writing     & 6.25 & 1.25 & 1.05 & 1.10 \\
    Qwen-7B & Roleplay    & 5.35 & 1.20 & 1.20 & 1.05 \\
    Qwen-7B & Humanities  & 5.50 & 1.00 & 1.00 & 1.00 \\
    Qwen-7B & Reasoning   & 4.10 & 1.20 & 1.40 & 1.00 \\
    Qwen-7B & Math        & 8.40 & 2.50 & 1.65 & 1.80 \\
    Qwen-7B & Coding      & 5.10 & 1.40 & 1.30 & 1.30 \\
    Qwen-7B & Extraction  & 6.20 & 2.00 & 1.65 & 1.15 \\
    Qwen-7B & STEM        & 5.40 & 1.05 & 1.00 & 1.00 \\
    \midrule
    Qwen-7B FT & Writing     & 5.85 & 1.20 & 1.10 & 1.00 \\
    Qwen-7B FT & Roleplay    & 5.25 & 1.20 & 1.10 & 1.15 \\
    Qwen-7B FT & Humanities  & 5.25 & 1.00 & 1.00 & 1.00 \\
    Qwen-7B FT & Reasoning   & 4.65 & 2.35 & 1.95 & 1.50 \\
    Qwen-7B FT & Math        & 5.80 & 2.25 & 2.00 & 1.35 \\
    Qwen-7B FT & Coding      & 4.65 & 1.90 & 1.75 & 1.05 \\
    Qwen-7B FT & Extraction  & 7.00 & 2.90 & 1.40 & 1.75 \\
    Qwen-7B FT & STEM        & 4.50 & 1.05 & 1.00 & 1.00 \\
    \bottomrule
  \end{tabularx}
\end{table}
\endgroup
\FloatBarrier

\subsection{Does supervised fine-tuning reduce the language gaps for the Qwen models?}
\label{sec:rq4}
Swahili is the only gain whose interval stays above 0. The rise is mostly on the first turn, from 1.53 to 1.98. The second turn moves from 1.38 to 1.49.

Luganda rises by 0.13, from 1.28 to 1.41, and the interval includes 0. Turn 1 goes from 1.43 to 1.59, and turn 2 from 1.14 to 1.24.

Kinyarwanda, the held-out language, rises by 0.05, from 1.18 to 1.23, and the interval includes 0. Turn 1 rises from 1.16 to 1.29, and turn 2 falls from 1.19 to 1.16.

English falls by 0.42, but the interval includes 0. Most of that change is math, which drops from 8.40 to 5.80 and accounts for 0.33 of the overall fall. Two thirds of the training examples are single-turn Swahili and Luganda instructions. A plausible reading is that this mix pulled the model away from its English math behavior, but this run does not test that cause.Table~\ref{tab:rq4-sft}.

\begin{table}[!htbp]
  \centering
  \small
  \setlength{\tabcolsep}{6pt}
  \caption{Fine-tuning comparison for Qwen-7B (G-QWEN-7B vs. G-FT-7B).}
  \label{tab:rq4-sft}
  \begin{tabular}{lrrr}
    \toprule
    Language & Base avg & FT avg & SFT $\Delta$ \\
    \midrule
    eng & 5.79 & 5.37 & $-0.42$ \\
    swh & 1.45 & 1.73 & 0.28 \\
    lug & 1.28 & 1.41 & 0.13 \\
    kin & 1.18 & 1.23 & 0.05 \\
    \bottomrule
  \end{tabular}
\end{table}
\FloatBarrier

\section*{Limitations}
 Our evaluation focuses on a small set of low-resource languages and a limited pool of multi-turn instruction-following tasks; results may not generalize to other languages, domains, or interaction styles. Second, automatic metrics and rubric-based judgments may miss important aspects of conversational utility (e.g., long-horizon coherence, safety, and cultural nuance), and our human evaluation scale is necessarily limited. Finally, we do not provide a comprehensive analysis of cost and latency trade-offs or perform testing for adversarial prompts or code-switching, which we leave to future work.


\bibliography{custom}

\end{document}